\documentclass[conference]{IEEEtran}
\usepackage{times}
\usepackage{amsmath,amssymb}
\usepackage{graphicx}
\usepackage{algorithm}
\usepackage{algpseudocode}

\usepackage[numbers]{natbib}
\usepackage{multicol}
\usepackage[bookmarks=true]{hyperref}
\usepackage{todonotes}

\usepackage{amsmath,amsfonts,bm}

\def\eqref#1{equation~\ref{#1}}

\def\1{\bm{1}}

\def\rmI{{\mathbf{I}}}

\def\va{{\bm{a}}}
\def\vb{{\bm{b}}}

\def\ve{{\bm{e}}}

\def\vv{{\bm{v}}}
\def\vw{{\bm{w}}}
\def\vx{{\bm{x}}}
\def\vy{{\bm{y}}}

\def\veps{{\bm{\epsilon}}}

\def\mD{{\bm{D}}}
\def\mE{{\bm{E}}}

\def\mG{{\bm{G}}}

\def\mJ{{\bm{J}}}

\DeclareMathAlphabet{\mathsfit}{\encodingdefault}{\sfdefault}{m}{sl}
\SetMathAlphabet{\mathsfit}{bold}{\encodingdefault}{\sfdefault}{bx}{n}

\DeclareMathOperator*{\argmin}{arg\,min}

\renewcommand{\eqref}[1]{Eq.~(\ref{#1})}

\begin{document}

\title{Learning Reusable Actions from Demonstrations via Sparse Coding}


\author{
\authorblockN{Yeonwoo Seo$^{*}$, Jeongsol Kim$^{*}$, Yoojin Oh, Jong Chul Ye}
\authorblockA{
KAIST AI\\
\{yeonwoo, jeongsol, yoojin.oh, jong.ye\}@kaist.ac.kr\\
$^{*}$Equal contribution}
} 
\maketitle


\begin{abstract}
Existing generalist robot policies learn diverse behaviors through task-conditioned behavior cloning but often require extensive demonstrations. In contrast, tool-based approaches enable explicit action reuse but rely on predefined action primitives. In this work, we bridge these two paradigms by learning reusable action components directly from demonstrations via sparse coding. Rather than explicitly defining primitives in the action space, we represent behaviors in the parameter space as sparse combinations of lightweight LoRA adapters. Inspired by K-SVD and its use of redundant dictionaries for sparse representation, we introduce a principled framework that learns a dictionary of reusable action adapters and a router that selectively composes them. This framework enables robot policies to generalize to novel tasks by recombining previously learned action components.
\end{abstract}

\IEEEpeerreviewmaketitle

\begin{figure*}[t]
\centering
\includegraphics[width=\textwidth]{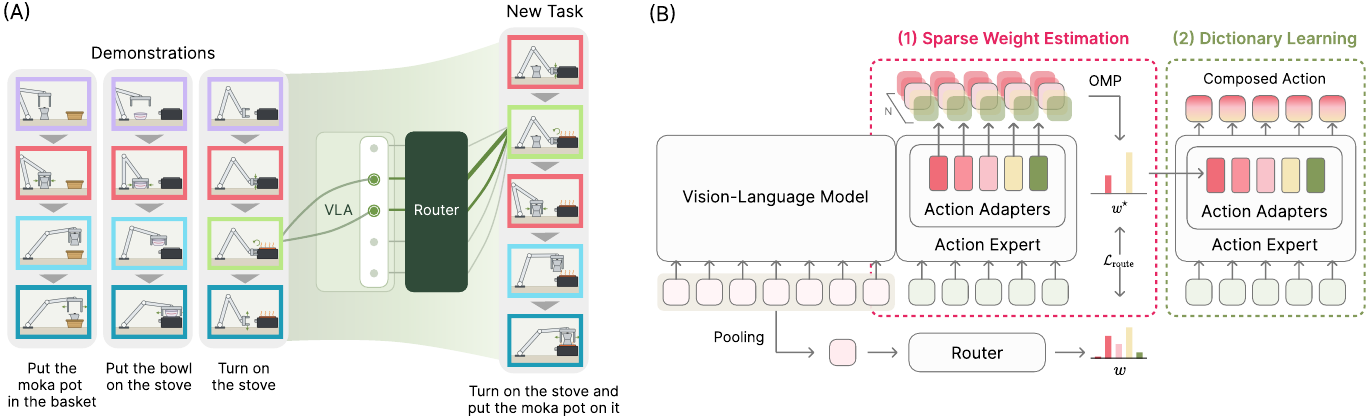}
\caption{\textbf{Overview.} (A) Our method learns action adapters that each capture a reusable action component shared across the demonstrations of different tasks, without action-level annotations. For an unseen task, a router recombines these action adapters according to the current observation and instruction to generate the actions the task requires.  (B) During training, sparse weight estimation (1) uses OMP to estimate the composition weights $\vw^\star$ of the action adapters for each demonstrated transition, and dictionary learning (2) updates the adapters by behavior cloning with their composition under $\vw^\star$. The router learns to predict the composition weights $\vw$ from the pooled embedding of the policy input.}
\vspace{-0.5cm}
\label{fig:main}
\end{figure*}

\section{Introduction}
\label{sec:intro}

Generalist robot policies aim to perform a diverse range of tasks across varying environments by generating proper actions conditioned on task instructions and observations~\cite{team2024octo, o2024open, zitkovich2023rt}.
Recent approaches have increasingly adopted flow-based generative models to build generalist robot policies, leveraging their capability to model complex action distributions~\cite{shukor2025smolvla,intelligence2025pi_, fang2026molmoact2}.
While these approaches have demonstrated strong performance across multiple tasks, learning diverse behaviors through task-conditioned behavior cloning requires extensive demonstrations covering a wide range of tasks and environmental configurations.
Such requirements introduce a significant challenge to scalability, as collecting large-scale and diverse robot demonstrations remains costly.

An alternative direction leverages pretrained vision-language models for robotic control through structured action interfaces and tool-based execution~\cite{qu2026roboharness, chen2026show}.
These approaches enable complex tasks to be performed by composing reusable action tools, but often rely on predefined action primitives.

In this work, we propose a framework for discovering semantically meaningful and reusable action components directly from demonstrations, rather than relying on predefined action primitives or task-specific tools. Our key insight is to shift the representation of reusable actions from action space to parameter space, where complex behaviors can be represented as sparse combinations of lightweight LoRA-based adapters.

Inspired by sparse coding in the human brain and its computational realization through redundant dictionary learning, particularly K-SVD~\cite{aharon2006ksvd}, we learn a dictionary of action adapters that capture semantically meaningful action components without explicit action-level annotations. A learned router selectively activates and combines these adapters in LoRA parameter space, enabling the robot policy to generalize to novel tasks by reusing and recombining previously acquired action components.
A central finding of this work is that the principle of sparse representation, widely studied in biological neural systems, also extends to robot action learning: semantically meaningful and reusable action components can emerge naturally through sparse coding over a redundant dictionary in the parameter space. This finding establishes a principled connection between sparse coding and compositional robot learning, providing a framework for discovering and composing reusable actions toward generalist robot policies.

On two LIBERO benchmarks and on a real robot, we evaluate whether our sparse coding framework enables robot policies to perform unseen tasks by reusing previously learned action components.
Our framework improves the success rate over a LoRA adapter of the same size from 54.2\% to 66.7\% on LIBERO-OOD and from 60.5\% to 75.5\% on the real robot.
It also outperforms the baselines on the long-horizon LIBERO-10 tasks with zero, one, and five demonstrations, after being trained on the short-horizon LIBERO-90 tasks.
Furthermore, our analysis shows that the learned adapters indeed specialize in different phases of manipulation, such as grasping or releasing.

\section{Preliminaries}
\label{sec:prelim}

\subsection{Behavior Cloning and Flow-Based Policy}

Let $\pi_\theta$ be a flow-based policy that generates an action 
chunk $\va$ from Gaussian noise $\veps \sim \mathcal{N}(0,\rmI)$ 
by solving a flow ODE~\cite{liu2023flow}.
Given a human demonstration dataset  $\mathcal{D}=\{(\vx^{(\tau)},\va^{(\tau)})\}_{\tau=1}^{T}$, where $\vx$ includes the robot state, observations, and task instruction, and $\va$ denotes the demonstrated action chunk,  we index all $T$ transitions by $\tau$ regardless of their task or trajectory.
Behavior cloning of $\pi_\theta$ is performed by minimizing the flow matching loss~\cite{lipman2023flow}:
\begin{equation}
    \min_\theta \ell(\theta; \mathcal{D}) := \mathbb{E}_{(\vx,\va)\sim\mathcal{D},t,\veps} \|\vv_\theta(\va_t,t,\vx)-(\veps-\va)\|_2^2,
    \label{eq:bc}
\end{equation}
where $\va_t=(1-t)\va+t\veps$ denotes the noisy interpolation of $\va$ at flow time $t\sim\mathcal{U}(0,1)$.

\section{Methods}
\label{sec:method}
Our goal is to learn a composable robot policy under the same supervision as conventional behavior cloning, without requiring additional skill annotations. To this end, we retain the behavior cloning objective in \eqref{eq:bc} while introducing a composable policy parameterization.

\subsection{Problem Definition}
\label{sec:problem}

Given a pretrained policy $\pi_\theta$, we introduce $N$ redundant action adapters using low-rank adaptation (LoRA)~\cite{hu2021lora}, each intended to encode a reusable action component.
The action adapters are applied only to the action head. Within the shared policy parameters $\theta$, only the vision encoder and a shared LoRA adapter on the vision-language backbone are trainable.
Let $\mE=[\Delta\theta_1,\ldots,\Delta\theta_N]$ denote the redundant dictionary of vectorized adapter parameter updates. For the $\tau$th demonstrated transition, we define the effective policy parameters as
\begin{equation}
    \theta^{(\tau)} = \theta + \mE\vw^{(\tau)},
    \label{eq:compositional-policy}
\end{equation}
where $\vw^{(\tau)} \in \Delta^{N-1}$ denotes the {\em sparse} composition weights on the probability simplex, shared across all adapted layers and flow steps for the action chunk $\va^{(\tau)}$.
Collecting the weights as $W=[\vw^{(1)},\ldots,\vw^{(T)}]\in\mathbb{R}^{N\times T}$, we extend the behavior cloning objective in \eqref{eq:bc} to jointly learn the shared parameters, action adapters, and composition weights:
\begin{equation}
    \min_{\theta,\mE,W} \frac{1}{T}\sum_{\tau=1}^{T} \ell\left(\theta+\mE\vw^{(\tau)}; \vx^{(\tau)},\va^{(\tau)}\right),
    \label{eq:compositional-bc}
\end{equation}
where $\ell(\theta;\vx,\va)$ denotes the sample-wise behavior cloning loss.
However, this reparameterization alone does not necessarily encourage individual adapters to learn reusable action components. To this end, we draw upon the principles of sparse coding.

\subsection{Learning Decomposable Actions via Sparse Coding}
\label{sec:skill-discovery}

The fundamental principle of sparse coding is that complex 
signals can be represented as sparse linear combinations of 
atoms drawn from a learned overcomplete dictionary. 
Originally motivated by efficient coding in biological 
visual systems, sparse coding encourages the emergence of 
meaningful structural components from data without explicit 
annotations~\cite{olshausen1996emergence,olshausen1997sparse}.
This principle also provides a natural inductive bias for 
learning reusable components shared across multiple 
tasks~\cite{kumar2012learning,ruvolo2013ella}.
Our key insight is that semantically meaningful and reusable 
action components can emerge through sparse dictionary 
learning, without explicitly 
defining or annotating action primitives.
Inspired by K-SVD~\cite{aharon2006ksvd}, we extend this 
principle to robot action learning by alternately learning between 
sparse weight estimation and dictionary updates.

\noindent
\textbf{Sparse weight estimation.}
With $\theta$ and $\mE$ fixed, we formulate the sparse coding problem by imposing a sparsity constraint on the composition weights in \eqref{eq:compositional-bc}:
\begin{align}
    \min_{W} \quad & \frac{1}{T}\sum_{\tau=1}^{T} \ell\left(\theta+\mE\vw^{(\tau)}; \vx^{(\tau)},\va^{(\tau)}\right) \label{eq:sparse-bc}\\
    \text{s.t.} \quad & \vw^{(\tau)} \in \Delta^{N-1}, \quad \|\vw^{(\tau)}\|_0 \leq s, \quad \forall\tau, \nonumber
\end{align}
where $s$ denotes the maximum number of active adapters per action chunk.

Composing adapters in the parameter space rather than the action space allows for more expressive action composition, but makes the objective in \eqref{eq:sparse-bc} nonlinear with respect to the composition weights.
To address this issue, we rewrite the flow matching loss for each demonstrated transition as
\begin{align}
    \ell(\theta+\mE\vw;\vx,\va) &= \mathbb{E}_{t,\veps} \|\vv_{\theta+\mE\vw}-(\veps-\va)\|_2^2 \nonumber\\
    &= \mathbb{E}_{t,\veps} \|(\vv_{\theta+\mE\vw}-\vv_\theta)-\vy\|_2^2,
    \label{eq:residual-fm}
\end{align}
where $\vy := (\veps-\va)-\vv_\theta$ denotes the flow matching residual of the shared policy, and the network inputs $(\va_t,t,\vx)$ are omitted for brevity.
Our goal is then to find a sparse combination of action adapters that explains $\vy$.
Using a first-order Taylor expansion around $\theta$, we obtain
\begin{equation}
    \vv_{\theta+\mE\vw}-\vv_\theta \approx \mJ_\theta\mE\vw \approx \mD\vw,
    \label{eq:linear-composition}
\end{equation}
where $\mJ_\theta$ denotes the Jacobian of the velocity network with respect to $\theta$, and $\mD=[\delta_1,\ldots,\delta_N]$ is the corresponding dictionary in the velocity space.
Instead of computing Jacobian-vector products, we use the finite-difference approximation $\delta_k := \vv_{\theta+\Delta\theta_k}-\vv_\theta \approx \mJ_\theta\Delta\theta_k$.
This approximation neglects higher-order terms but exactly recovers the velocity difference for a single adapter with unit weight.
The objective in \eqref{eq:residual-fm} is then approximated as
\begin{align}
    \mathcal{L}(\vw) := \mathbb{E}_{t,\veps}\|\vy-\mD\vw\|_2^2 = c-2\vb^\top\vw+\vw^\top\mG\vw,
    \label{eq:quadratic-objective}
\end{align}
where $\mG=\mathbb{E}_{t,\veps}[\mD^\top\mD]$, $\vb=\mathbb{E}_{t,\veps}[\mD^\top\vy]$, and $c=\mathbb{E}_{t,\veps}[\|\vy\|_2^2]$.
These terms are estimated using $K$ independent draws of $(t,\veps)$ per training sample, allowing us to evaluate $\mathcal{L}(\vw)$ for different weights without additional policy forward passes.

By relaxing the unit-sum constraint, we approximately solve the sparse coding problem using nonnegative orthogonal matching pursuit (OMP)~\cite{pati1993omp,aharon2005nnksvd}:
\begin{equation}
    \widetilde{\vw} \approx \argmin_{\vw\geq 0,\,\|\vw\|_0\leq s} \mathcal{L}(\vw).
    \label{eq:omp}
\end{equation}
Conventional nonnegative OMP first selects an adapter by minimizing the single-adapter surrogate loss
\begin{equation}
    L_k := \min_{\alpha\geq0}\mathcal{L}(\alpha\ve_k) = c-\frac{\max(b_k,0)^2}{G_{kk}},
    \label{eq:initial-selection}
\end{equation}
where $G_{kk}>0$ and $\ve_k$ is the $k$th standard basis vector, and initializes the weights as
\begin{equation}
    \vw_{\mathrm{init}} = \frac{\max(b_{k_1},0)}{G_{k_1k_1}}\ve_{k_1}.
    \label{eq:initial-weight}
\end{equation}
It then iteratively selects the remaining adapter with the largest positive normalized residual correlation and refits the nonnegative weights over the selected adapters, until $s$ adapters are selected or no positive correlation remains.

\noindent
\textbf{Dictionary learning.}
Given the estimated composition weights $W^\star$, we update $\theta$ and $\mE$ by taking stochastic gradient steps on \eqref{eq:compositional-bc} with $W^\star$ fixed, reusing one of the $K$ draws of $(t,\veps)$.
Each demonstrated transition provides gradients only to the selected adapters (i.e., those with $w_k^\star>0$), with the gradient contribution weighted by its composition weight, while the shared parameters receive gradients from all transitions.

By alternating between sparse weight estimation and adapter updates, we encourage individual adapters to specialize in recurring action components across demonstrations.
To distinguish adapters at the beginning of training, we parameterize each adapter as $\Delta\theta_k=B_kA_k$ and follow the standard LoRA initialization for $A_k$, but independently initialize $B_k$ from $\mathcal{N}(0,\sigma^2)$ rather than setting it to zero, which would make all initial velocity corrections $\delta_k$ identical.

\subsection{Learning to Compose Action Adapters}
\label{sec:routing}
\label{sec:task-similarity}

\noindent
\textbf{Router learning.}
While the estimated composition weights encode how the action adapters should be combined to perform each demonstrated behavior, they are specific to individual demonstrated transitions.
To compose the learned adapters for unseen observations or tasks, we train a router to predict the composition weights from the policy input alone.
Given a pooled embedding $h(\vx)$ of the policy input, we train the router $r_\phi$ using the cross-entropy loss:
\begin{equation}
    \mathcal{L}_{\text{route}}(\phi) = -\mathbb{E}_{(\vx,\va)\sim\mathcal{D}} \left[\operatorname{sg}[\vw^\star]^\top \log r_\phi(\operatorname{sg}[h(\vx)])\right],
    \label{eq:router-loss}
\end{equation}
where $\vw^\star$ denotes the normalized weights estimated by OMP for $(\vx,\va)$ and $\operatorname{sg}[\cdot]$ denotes the stop-gradient operator.
At inference, we directly use the predicted weights $\vw=r_\phi(h(\vx))\in\Delta^{N-1}$ without imposing sparsity and generate an action chunk using the composed policy in \eqref{eq:compositional-policy}.

\noindent
\textbf{Router guidance.}
Conventional OMP estimates the composition weights solely based on the reconstruction objective. However, the resulting adapter assignments may not be predictable from the policy input alone.
To address this issue, we incorporate router predictions into the initial adapter selection using the single-adapter loss $L_k$ in \eqref{eq:initial-selection}:
\begin{equation}
    k_1 = \argmin_{k:G_{kk}>0}
    \left[L_k-\beta\log \operatorname{sg}[r_\phi(h(\vx))_k]\right],
    \label{eq:router-guidance}
\end{equation}
where $\beta$ controls the strength of router guidance.
Since the router is not informative at the beginning of training, we gradually increase $\beta$ from zero.

\noindent
\textbf{Cross-task guidance.}
While router guidance encourages consistency between adapter selection and router prediction, it does not explicitly encourage similar tasks to share action adapters.
To further promote cross-task adapter reuse, we incorporate instruction similarity into adapter selection.
Let $\mathbf{z}_i$ denote the mean token embedding of the instruction for task $i$, centered across training tasks and normalized.
We measure the instruction similarity between tasks $i$ and $j$ as $\kappa_{ij}=\max(0,\mathbf{z}_i^\top\mathbf{z}_j)$ for $i\neq j$ and set $\kappa_{ii}=0$ to exclude the assignment history of the task itself.

We divide each demonstration trajectory into $M$ equal progress bins and maintain an exponential moving average $\mathbf{H}_{j,p}\in\Delta^{N-1}$ of the estimated composition weights for task $j$ at progress bin $p$.
For a transition of task $i$ at progress bin $p$, we aggregate the composition weights of other tasks according to their instruction similarity:
\begin{equation}
    q_k(i,p) = (1-\eta)
    \frac{\sum_j \kappa_{ij}H_{j,p,k}}{\sum_j \kappa_{ij}}
    + \frac{\eta}{N},
    \label{eq:task-guidance}
\end{equation}
where $\eta\in(0,1]$ is the smoothing coefficient and the sums are over tasks with available statistics at bin $p$.
Using this distribution, we extend \eqref{eq:router-guidance} as
\begin{equation}
    k_1 = \argmin_{k:G_{kk}>0}
    \left[
        L_k
        -\beta\log\operatorname{sg}[r_\phi(h(\vx))_k]
        -\gamma\log q_k(i,p)
    \right],
    \label{eq:guided-selection}
\end{equation}
where $\gamma$ controls the strength of instruction-similarity guidance.
This encourages similar tasks to reuse common action adapters at corresponding stages of their execution.
Since the estimated composition weights are not informative at the beginning of training, we gradually introduce instruction-similarity guidance after the router warm-up.
Both guidance terms are used only for initial adapter selection during training.
Algorithm~\ref{alg:training} summarizes the overall training procedure.

\begin{algorithm}[!ht]
\caption{Learning Composable Action Adapters}
\label{alg:training}
\begin{algorithmic}[1]
\Require $\mathcal{D}, \pi_\theta, N, s, K$
\Ensure $\theta,\mE,\phi$
\State Initialize $\mE,\phi$ and usage statistics $H$
\While{not converged}
    \State Sample a mini-batch $\mathcal{B}\subset\mathcal{D}$
    \State \textbf{Step 1: Sparse weight estimation}
    \For{each $(\vx,\va)\in\mathcal{B}$}
        \State Sample $\{(t_j,\veps_j)\}_{j=1}^{K}$
        \State Compute $\mG,\vb,c$ via \eqref{eq:quadratic-objective}
        \State Compute $q(i,p)$ via \eqref{eq:task-guidance}
        \State Select $k_1$ via \eqref{eq:guided-selection}
        \State Initialize $\vw_{\mathrm{init}}$ via \eqref{eq:initial-weight}
        \State $\vw^\star\gets\text{OMP}(\mG,\vb,c,k_1,\vw_{\mathrm{init}},s)$
    \EndFor
    \State \textbf{Step 2: Adapter update}
    \State Update $\theta,\mE$ via \eqref{eq:compositional-bc} with $W^\star$ fixed
    \State \textbf{Step 3: Router update}
    \State Update $\phi$ via \eqref{eq:router-loss} with $W^\star$ fixed
    \State Update adapter usage history $H$
\EndWhile
\end{algorithmic}
\end{algorithm}

\section{Experiments}
\label{sec:exp}

\subsection{Experimental Setup}
\label{sec:benchmarks}
\label{sec:impl}
We evaluate our method on two LIBERO~\cite{liu2023libero} benchmarks and on a real robot (Section~\ref{sec:exp-real}). To assess generalization to new tasks, the evaluation tasks in all settings do not overlap with the training tasks.

\noindent
\textbf{LIBERO-OOD.} We train for 10k steps on the 30 tasks in LIBERO-Goal, LIBERO-Object, and LIBERO-Spatial, using 1,314 demonstrations. We evaluate without adaptation on LIBERO-Goal-OOD and LIBERO-Spatial-OOD~\cite{li2025confined}. Each suite contains 10 tasks that recombine skills demonstrated in separate training tasks, such as moving an object from one scene to a goal location shown only in another.

\noindent
\textbf{LIBERO-90 $\rightarrow$ LIBERO-10.} We train for 40k steps on short-horizon LIBERO-90 tasks and evaluate on the 10 long-horizon LIBERO-10 tasks, most of which chain two manipulation steps. We report the success rate without adaptation and after adapting with $k\in\{1,5\}$ demonstrations per task for 20 and 100 steps, respectively, which updates only the action adapters and the router, if present, while shared parameters $\theta$ stay frozen. For $\pi_{0.5}$, which has no adapters, adaptation updates only its action expert. Every method adapts on the same $k$ demonstrations.

\noindent
\textbf{Baselines.} We compare with $\pi_{0.5}$~\cite{intelligence2025pi_}, fine-tuned with its official recipe. $\pi_{0.5}$-LoRA follows our recipe but replaces the eight routed rank-16 action adapters with a single rank-128 adapter on the same layers. It has the same 56.2M trainable parameters and uses the same shared parameters, data, and training as our method, isolating the effect of decomposing the policy into routed adapters. AtomicVLA~\cite{zhang2026atomicvla} also decomposes the policy into skills. It builds on $\pi_{0.5}$ and routes each action to an expert for the current atomic skill, learned from atomic-skill annotations generated with a video-language model.

\noindent
\textbf{Policy and adapters.} We build on $\pi_{0.5}$~\cite{intelligence2025pi_}. The shared parameters $\theta$ consist of the full vision encoder and one rank-16 adapter on the vision-language backbone, shared by all adapters and never routed. Each of the $N=8$ action adapters has rank 16 and is applied to every layer of the action expert.

\noindent
\textbf{Weight estimation and router.} We estimate weights using $K=8$ noise draws per sample and select at most $s=2$ adapters. The router-guidance strength is $\beta=0.03$, and the instruction-similarity guidance strength is $\gamma=0.03$ on LIBERO-OOD and $\gamma=0.002$ on LIBERO-90. The router is an MLP on the pooled embedding.

\noindent
\textbf{Optimization and evaluation.} We train the policy with AdamW at learning rate $10^{-4}$ and batch size 64. The policy predicts action chunks of 10 steps, and the router is queried once per chunk. We run 50 evaluation episodes for every task.

\subsection{Main Results}
\label{sec:exp-main}
\label{sec:exp-ood}
\label{sec:exp-90to10}
\begin{table}[t]
\centering
\caption{\textbf{Main results.} Success rate (\%) on LIBERO-OOD and on LIBERO-10 after training on LIBERO-90, with 0, 1, or 5 adaptation demonstrations per task. Best in \textbf{bold}.}
\label{tab:main}
\setlength{\tabcolsep}{4pt}
\begin{tabular}{lcccccc}
\hline
 & \multicolumn{3}{c}{LIBERO-OOD} & \multicolumn{3}{c}{LIBERO-10 (demos)} \\
\cline{2-4}\cline{5-7}
Method & Spatial & Goal & Avg. & 0 & 1 & 5 \\
\hline
$\pi_{0.5}$ & 26.6 & 55.0 & 40.8 & 16.0 & 11.6 & 22.8 \\
$\pi_{0.5}$-LoRA & 39.2 & 69.2 & 54.2 & 12.2 & 14.4 & 15.0 \\
AtomicVLA & 37.4 & 46.0 & 41.7 & 11.6 & 13.0 & 12.0 \\
\hline
Ours & \textbf{54.6} & \textbf{78.8} & \textbf{66.7} & \textbf{18.4} & \textbf{19.8} & \textbf{24.2} \\
\hline
\vspace{-0.7cm}
\end{tabular}
\end{table}

Table~\ref{tab:main} compares our method with the baselines.

\noindent
\textbf{Compositional generalization on LIBERO-OOD.} We examine whether the learned skills can be recombined to solve new tasks without any adaptation.
Our method achieves the highest average success rate of 66.7\%, compared with 54.2\% for $\pi_{0.5}$-LoRA, 41.7\% for AtomicVLA, and 40.8\% for $\pi_{0.5}$.
This suggests that composing skills learned in separate training tasks generalizes better to their new combinations than a single adapter trained on the same data.

\noindent
\textbf{Long-horizon generalization on LIBERO-10.} We examine whether the learned skills generalize to longer tasks, without adaptation and after adaptation with a few demonstrations.
Our method achieves the highest success rate of 18.4\% without adaptation, compared with 16.0\% for $\pi_{0.5}$, 12.2\% for $\pi_{0.5}$-LoRA, and 11.6\% for AtomicVLA, and remains the highest after adaptation with 1 and 5 demonstrations, reaching 24.2\%.
This suggests that the learned skills transfer to new long-horizon tasks and provide an effective basis for adapting to them from a few demonstrations.

\subsection{Emergent Skill Specialization}
\label{sec:exp-analysis}
\begin{figure}[t]
\centering
\includegraphics[width=\linewidth]{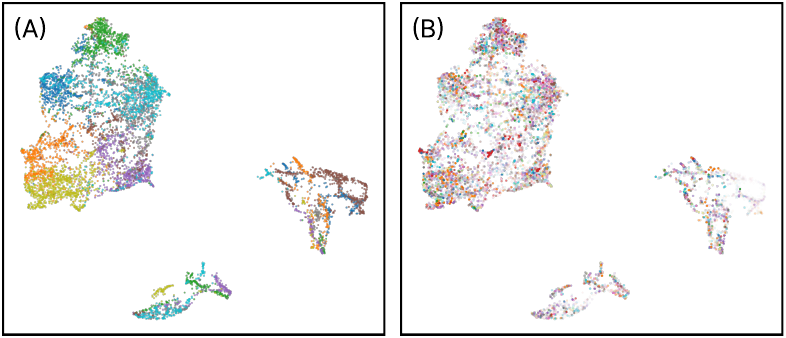}
\vspace{-0.7cm}
\caption{\textbf{Skill specialization on LIBERO-OOD.} UMAP of the change that a single adapter makes to the generated action chunk at each frame of the training demonstrations. (A) Points colored by adapter. (B) Points colored by task, with opacity proportional to their router weight. Points cluster by adapter rather than by task, indicating that each adapter changes the action in its own way and is shared across tasks.}
\label{fig:umap}
\end{figure}

By analyzing how the router weight of each adapter varies with the motion of the robot on the training demonstrations, we find that each adapter is used in a distinct part of manipulation.
On LIBERO-OOD, for example, one adapter is used while the gripper is open, and its weight drops to about a fifth once an object is held.
Among the others, one is used when the gripper closes on an object, one while the grasped object is carried down toward its target, and two only when the gripper opens to release it.
The adapters trained on LIBERO-90 divide manipulation in the same way.
In contrast, as shown in Figure~\ref{fig:umap}, no adapter is tied to a specific task.
This indicates that, without annotation, the adapters come to divide manipulation into parts that recur across tasks, such as grasping and releasing an object.

\subsection{Ablation Studies}
\label{sec:exp-ablation}

\begin{table}[t]
\centering
\caption{\textbf{Ablation studies.} Success rate (\%) when one component of Ours is changed at a time.}
\label{tab:ablation}
\label{tab:abl-routing}
\label{tab:abl-t0}
\label{tab:abl-n}
\label{tab:abl-design}
\setlength{\tabcolsep}{4pt}
\begin{tabular}{lcccc}
\hline
 & \multicolumn{3}{c}{LIBERO-OOD} & LIBERO-10 \\
\cline{2-4}\cline{5-5}
 & Spatial & Goal & Avg. & 0 demo \\
\hline
Ours ($s=2$, $N=8$) & 54.6 & 78.8 & 66.7 & 18.4 \\
\hline
\multicolumn{5}{l}{\textit{Guidance terms}} \\
\quad No guidance & 49.8 & 70.0 & 59.9 & 13.2 \\
\quad Router guidance only & 35.8 & 68.2 & 52.0 & 17.0 \\
\quad Instruction guidance only & 55.4 & 74.8 & 65.1 & 13.4 \\
\multicolumn{5}{l}{\textit{Composition at inference}} \\
\quad Uniform weights & 48.4 & 73.2 & 60.8 & 12.8 \\
\quad Random adapter & 38.6 & 53.0 & 45.8 & 5.0 \\
\multicolumn{5}{l}{\textit{Maximum number of selected adapters}} \\
\quad $s=1$ & 37.4 & 66.8 & 52.1 & 10.8 \\
\quad $s=4$ & 51.0 & 80.6 & 65.8 & 12.0 \\
\quad $s=8$ & 53.6 & 69.2 & 61.4 & 10.2 \\
\multicolumn{5}{l}{\textit{Number of adapters (fixed number of trainable parameters)}} \\
\quad $N=4$ & 52.8 & 82.2 & 67.5 & 9.4 \\
\quad $N=16$ & 59.8 & 76.6 & 68.2 & 8.6 \\
\multicolumn{5}{l}{\textit{Shared-parameter training}} \\
\quad Frozen vision encoder & 38.2 & 45.6 & 41.9 & 9.2 \\
\quad Frozen shared parameters & 6.6 & 2.6 & 4.6 & 3.6 \\
\hline
\vspace{-0.7cm}
\end{tabular}
\end{table}

\noindent
\textbf{Guidance terms.} Table~\ref{tab:ablation} adds each guidance term to K-SVD weight estimation alone.
Router guidance raises LIBERO-10 from 13.2\% to 17.0\% but lowers the LIBERO-OOD average from 59.9\% to 52.0\%, whereas instruction-similarity guidance raises the LIBERO-OOD average to 65.1\% while leaving LIBERO-10 nearly unchanged at 13.4\%, showing that the two terms are complementary.

\noindent
\textbf{Composition at inference.} To test whether the gain comes from the router's composition or merely from mixing adapters, we replace the router weights at inference with uniform weights ($1/N$) or a random adapter per action chunk.
Each lowers the success rate on both benchmarks, by 5.9 and 20.9 points on the LIBERO-OOD average, respectively, indicating that state-dependent composition, rather than the mixture, drives performance.

\noindent
\textbf{Number of selected adapters.} Table~\ref{tab:ablation} varies $s$, the maximum number of adapters selected per sample during weight estimation.
Selecting up to two adapters performs best on both benchmarks.
Selecting a single adapter ($s=1$), which leaves no room for composition, lowers the LIBERO-OOD average by 14.6 points, and selecting up to eight ($s=8$) lowers it by 5.3 points.
This suggests that composing a few adapters works better than either using a single adapter or mixing many.

\noindent
\textbf{Number of adapters.} Table~\ref{tab:ablation} varies the number of adapters $N$ at a fixed number of trainable parameters, with rank $128/N$ per adapter.
On LIBERO-OOD, every $N\in\{4, 8, 16\}$ outperforms $\pi_{0.5}$-LoRA by at least 12.5 points on average, showing that the decomposition itself, rather than a specific $N$, drives the gain.
On LIBERO-10, however, only $N=8$ outperforms it.

\noindent
\textbf{Shared-parameter training.} Freezing the vision encoder lowers the success rate on both benchmarks, by 24.8 points on the LIBERO-OOD average, and freezing all shared parameters leaves the policy almost unable to succeed.
Thus, the action adapters cannot compensate for a frozen vision-language representation.

\subsection{Real-World Experiments}
\label{sec:exp-real}
\begin{table}[t]
\centering
\caption{\textbf{Real-world results.} Success rate (\%) over 50 trials per task on four tasks not in the training set.}
\label{tab:real}
\setlength{\tabcolsep}{3pt}
\begin{tabular}{lcc}
\hline
Task & $\pi_{0.5}$-LoRA & Ours \\
\hline
\multicolumn{3}{l}{\textit{OOD}} \\
\quad Put crumpled paper in pot, then close lid & 68.0 & \textbf{88.0} \\
\quad Put black ball in yellow cup & 72.0 & \textbf{82.0} \\
\multicolumn{3}{l}{\textit{Chained}} \\
\quad Put crumpled paper, then tennis ball in basket & 50.0 & \textbf{62.0} \\
\quad Put tennis ball in basket, then press green button & 52.0 & \textbf{70.0} \\
\hline
Avg. & 60.5 & \textbf{75.5} \\
\hline
\vspace{-0.8cm}
\end{tabular}
\end{table}

We evaluate whether the compositional generalization observed in simulation holds on a physical robot.
The robot is the right arm of a two-arm YAM station, with six revolute joints and a parallel gripper.
A top-down camera and a wrist camera observe the scene, and the policy sends absolute joint-angle commands at 30\,Hz.
We collect 834 teleoperated demonstrations of 15 tasks.
Ours and $\pi_{0.5}$-LoRA are trained on these demonstrations for 30k steps at batch size 64, predicting 30-step action chunks that span 1\,s, and Ours uses $\beta=0.03$ and $\gamma=0.002$.
We evaluate both policies without adaptation on four unseen tasks, and a trial is successful only when all steps of the instruction are completed.
The two OOD tasks pair an object with a target it is never paired with in training, and the two chained tasks connect steps that are never performed together in training.
As shown in Table~\ref{tab:real}, our method improves the overall success rate from 60.5\% to 75.5\% and outperforms $\pi_{0.5}$-LoRA on every task.

\section{Conclusion} 
\label{sec:conclusion}
We propose a framework for learning reusable actions from human demonstrations without skill annotations.
By reformulating the problem as policy composition with low-rank adaptations, we draw upon sparse representation, which offers a natural inductive bias for learning reusable components.
Our empirical evaluations demonstrate that the learned action components specialize in different parts of manipulation and can be recombined to perform unseen tasks, both in simulation and on a real robot.
We believe that learning and composing reusable actions directly from demonstrations opens up a promising direction for building scalable generalist robot policies.



\bibliographystyle{plainnat}
\bibliography{references}

\end{document}